\documentclass{article}

\usepackage{iclr2027_conference,times}
\iclrfinalcopy

\usepackage{amsmath,amsfonts,bm}

\def\eqref#1{equation~\ref{#1}}

\def\1{\bm{1}}

\DeclareMathAlphabet{\mathsfit}{\encodingdefault}{\sfdefault}{m}{sl}
\SetMathAlphabet{\mathsfit}{bold}{\encodingdefault}{\sfdefault}{bx}{n}

\usepackage{hyperref}
\usepackage{url}
\usepackage{graphicx}
\usepackage{booktabs}
\usepackage{amsmath}
\usepackage{multirow}
\usepackage{amssymb}
\usepackage{xcolor}
\usepackage{fvextra}

\title{
AffectLedger: Preserving Affective Evidence and Reconstructing
Longitudinal Context for LLM Agents
}

\author{Rui Zhang\\
School of Data Science and Engineering\\
East China Normal University\\
\texttt{10250350431@stu.ecnu.edu.cn}}

\begin{document}

\maketitle

\begin{abstract}
For memory-augmented LLM agents, retaining a longitudinal history does not guarantee that downstream reasoning receives the relevant evidence or its cross-time relationships. This gap is especially salient in affective histories, where interpreting local expressions often requires relating observations across interactions. We investigate longitudinal context construction through two complementary dimensions: historical evidence availability and cross-time representation. We introduce \textbf{AffectLedger}, a host-modular memory layer that separates persistent evidence preservation from access-time longitudinal context construction. At write time, it retains source-grounded local affective observations in an append-only Ledger. At memory access, it first assembles relevant observations into a bounded historical evidence sequence, then reconstructs compact, evidence-linked claims that make their supported cross-time relationships explicit. These claims supplement the existing memory Host's context without modifying its native memory procedures. Across five heterogeneous Hosts and two CloneMem history scales, AffectLedger improves accuracy in all ten comparisons (+3.10--13.98 percentage points). Controlled studies show that assembled evidence contributes utility before reconstruction, while relation-aware reconstruction produces shorter supplements with accuracy comparable to generic reconstruction. Compared with a persistent-account-plus-raw design, AffectLedger matches accuracy at 100k using 92.3\% fewer added downstream tokens, with an accuracy--context trade-off at 500k. Additional benchmarks show task-dependent benefits in integrating and updating distributed histories. These findings highlight the complementary utility of constructing explicit longitudinal context from revisitable evidence.
\end{abstract}

\section{Introduction}

\begin{figure}[t]
    \centering
    \includegraphics[width=\textwidth]{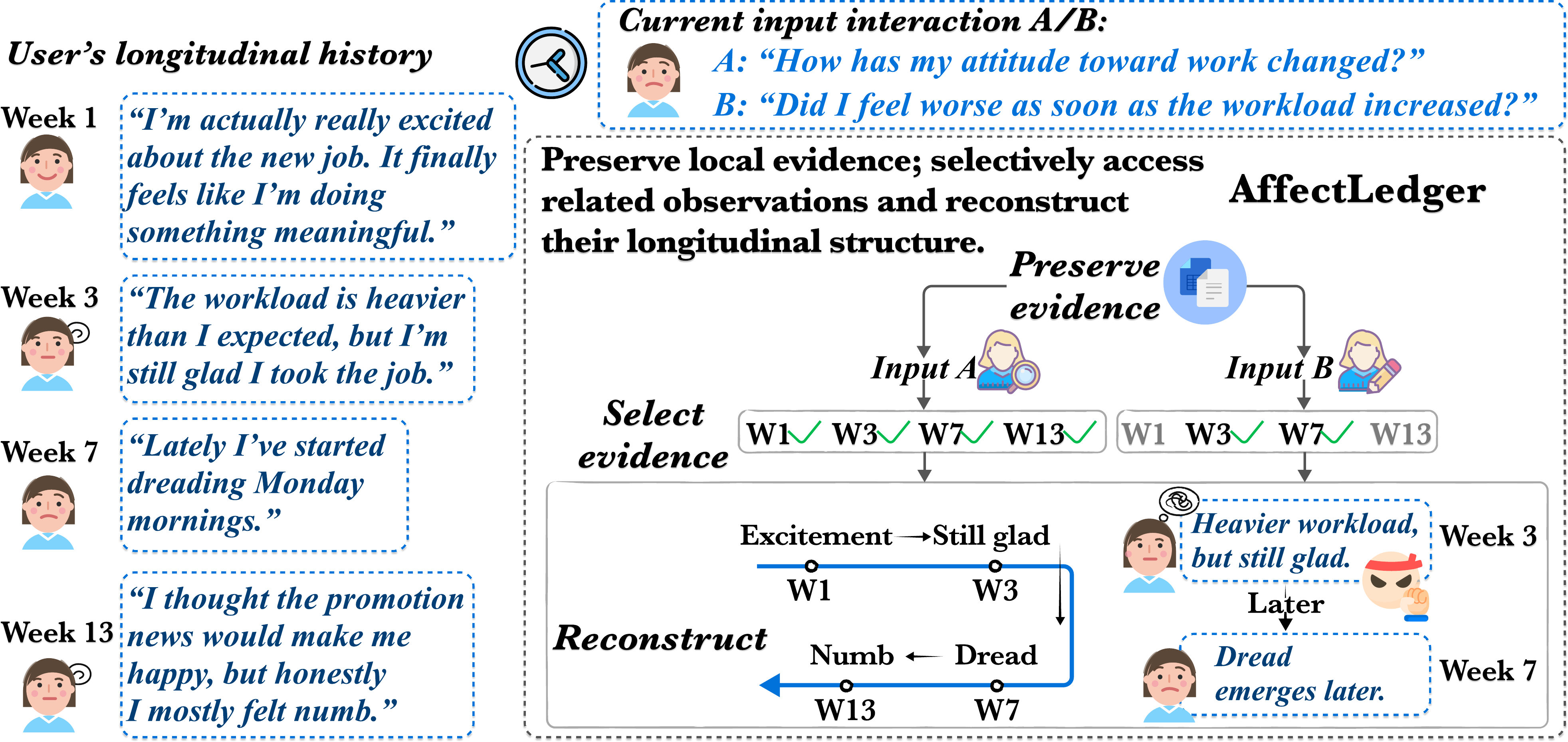}
    \caption{Motivating example.}
    \label{fig:motivation}
\end{figure}

Long-term memory enables LLM agents to preserve information across interactions and support personalized behavior beyond a single context window. Yet many downstream needs concern how a user's experiences, attitudes, and preferences evolve rather than what was expressed at an isolated moment. This challenge is particularly salient in affective histories, where context-dependent expressions may indicate persistence, change, reversal, or temporary exceptions over time. As illustrated in Figure~\ref{fig:motivation}, a user may initially feel excited about a new job, remain positive despite increasing workload, and later begin dreading work. Did I feel worse as soon as the workload increased? Understanding such a history requires more than isolated recall.

Local expressions provide evidence grounded in particular moments, but answering questions about an evolving history requires relating observations distributed across interactions. Long-term memory systems may retain these observations as episodes, extracted facts, summaries, or structured units, which are subsequently accessed for downstream use. However, the downstream model reasons over the context presented at memory access, rather than over the stored history in its entirety. To determine whether negative feelings began with increased workload or emerged later, that context must bring the relevant moments together in a form that makes their temporal relationships interpretable.

Existing long-term memory systems preserve and organize interaction histories through consolidation, structured representations, adaptive retrieval, and reconstruction~\citep{chhikara2025mem0,xu2025amem,pan2025secom,ji2026reconstructed,wang2026emem}. Affective and longitudinal approaches further model temporal states, situation-level information, and evolving user profiles~\citep{lu2025dynamic,liu2026ftamem,zheng2026crosstemporal,fang2026zifamem}. Across these directions, the context supplied for downstream reasoning remains an important design target: it must provide sufficient historical evidence and an appropriate representation of its cross-time relationships. This raises a complementary question: how can long-term memory systems construct usable longitudinal context from distributed historical evidence?

Addressing this question involves distinguishing the evidence retained in memory from the longitudinal account provided for downstream use. Local observations record what was expressed and when; an account organizes selected observations into a view of how the history unfolded. Moreover, different information needs may call for different evidence scopes and relational emphases, as illustrated in Figure~\ref{fig:motivation}. This motivates retaining revisitable evidence while allowing longitudinal context to be constructed over the relevant history.

We introduce \textbf{AffectLedger}, a host-modular memory layer that constructs longitudinal context from distributed affective evidence. At write time, it preserves source-grounded local observations in an append-only Ledger. At memory-access time, selective historical access assembles related observations into a bounded evidence sequence, after which relation-aware reconstruction organizes their supported cross-time structure into compact, evidence-linked natural-language claims. The resulting Ledger Supplement is supplied alongside the unchanged context of an existing memory Host. By separating revisitable evidence from the accounts constructed over it, AffectLedger provides an additional pathway from accumulated history to downstream context.

We evaluate AffectLedger through cross-Host, mechanism, and capability-level studies. On CloneMem, it provides positive accuracy gains across five heterogeneous memory Hosts at both 100k (4.30--13.98 percentage points) and 500k (3.10--6.29 points) history scales. Controlled comparisons show that assembled historical evidence contributes downstream utility before reconstruction, while reconstructed context improves over truncated raw evidence under comparable context budgets. Compared with generic reconstruction over the same selected evidence, the relation-aware policy produces shorter supplements with similar downstream accuracy. In memory-lifecycle comparisons, AffectLedger matches Fixed+Raw accuracy at 100k while reducing added downstream context by 92.3\%; at 500k, it reduces context by 91.4\% with a 1.70-point accuracy trade-off. Additional benchmarks reveal task-dependent effects, with positive patterns in historical integration, updating, and relational interpretation. Together, these results support the utility of constructing explicit longitudinal context as a complement to existing memory systems.

Our contributions are threefold:
\begin{itemize}
    \item We study the construction of usable longitudinal context from distributed historical evidence, distinguishing which observations are made available from how their supported cross-time relationships are represented for downstream reasoning.
    \item We introduce \textbf{AffectLedger}, a host-modular memory layer that preserves grounded affective observations, selectively assembles related history, and reconstructs evidence-linked longitudinal claims for downstream use.  
    \item We demonstrate complementary utility across heterogeneous memory Hosts and history scales, and characterize how evidence availability, relational representation, context constraints, and memory-lifecycle choices shape downstream utility and context efficiency.
\end{itemize}

\section{Method}
\label{sec:method}

\subsection{Problem Setup and Design Overview}
\label{sec:problem-setup}

\begin{figure}[t]
    \centering
    \includegraphics[width=\textwidth]{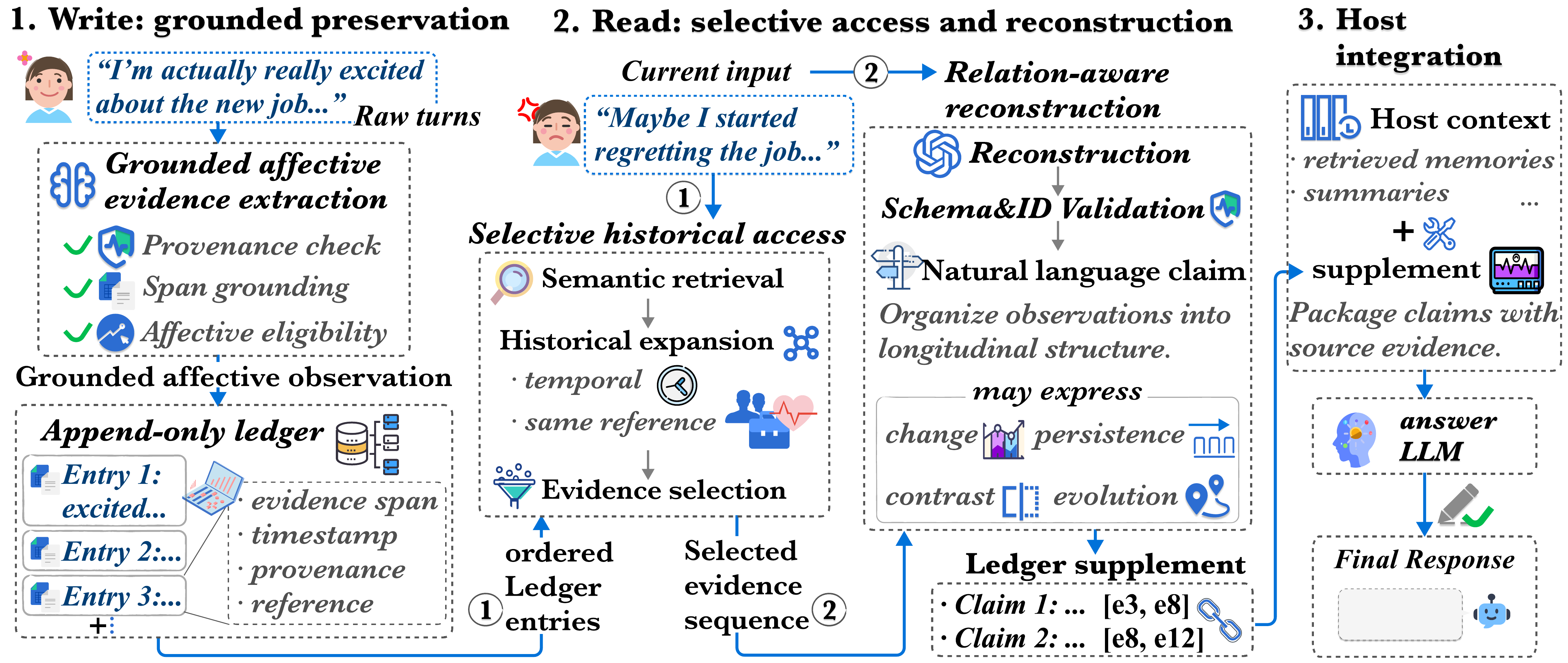}
    \caption{AffectLedger framework.}
    \label{fig:framework}
\end{figure}

Consider an agent maintaining long-term memory for a subject \(m\). Let \(x\) denote the current memory-access context, instantiated by the benchmark question in our QA evaluations. The existing memory Host produces its native context \(C_H(x)\), while AffectLedger constructs a supplementary context \(C_L(x)\). The downstream model receives both:
\[
C_H(x)\oplus C_L(x),
\]
where \(\oplus\) denotes contextual supplementation without modifying the Host's memory construction or retrieval procedure.

As illustrated in Figure~\ref{fig:framework}, AffectLedger separates persistent evidence preservation from access-time longitudinal organization. WRITE retains source-grounded local affective observations. READ first selects relevant historical evidence, then reconstructs its supported cross-time structure into compact, evidence-linked claims.

\subsection{Evidence-Preserving Write}
\label{sec:write}

\paragraph{Grounded local evidence.}
WRITE extracts local affective observations from source content attributable to the memory subject, grounding each in an exact evidence span. It also identifies what each expression concerns, such as a person, job, or event, so that related observations can later be accessed together. Earlier same-subject context may clarify ambiguous references but cannot serve as evidence for a new observation. Only source-grounded, affectively relevant observations are admitted to the Append-only Ledger.

\paragraph{Append-only Ledger.}
Validated observations are appended to a subject-specific, chronologically ordered Ledger \(\mathcal{L}_m\). Each entry retains its grounded evidence span, timestamp, source, provenance, and reference metadata. Earlier entries are not rewritten, and longitudinal accounts are not maintained as persistent state. The Ledger thus preserves local evidence that can be revisited and reorganized as future information needs arise.

\subsection{Selective Historical Access}
\label{sec:access}
Given the current context $x$, AffectLedger accesses the cutoff-visible Ledger $\mathcal{L}_m$ and constructs a bounded evidence sequence $E(x)$.
The objective is to assemble observations relevant to the current need, including historical context that direct semantic retrieval may overlook.

\paragraph{Semantic retrieval and historical expansion.}
Within an overall evidence budget of 16 observations, embedding similarity between \(x\) and grounded evidence spans identifies up to 8 semantic seeds. These provide topical anchors, but understanding their longitudinal significance may require observations beyond those most similar to the current context. AffectLedger therefore expands the candidate pool through two channels: same-reference expansion considers observations sharing a resolved reference with a seed, while temporal expansion considers observations in its historical neighborhood.

\paragraph{Evidence selection.}
Candidates are merged and deduplicated. All retrieved seeds are preserved, and up to 8 additional observations are selected, maintaining coverage from both expansion channels when available and applying relevance-based ranking under per-reference constraints. The resulting chronologically ordered sequence \(E(x)\) contains at most 16 observations and defines the evidence scope for reconstruction. Detailed budgets and selection rules are provided in Appendix.

\subsection{Relation-Aware Longitudinal Reconstruction}
\label{sec:reconstruction}

Selective access brings relevant observations into the same context, but does not itself establish how they relate across time. Given the selected evidence sequence \(E(x)\), an LLM-based reconstructor generates a compact set of evidence-linked natural-language claims:
\[
\mathcal{R}(x,E(x)) \rightarrow
\mathcal{C}(x)=(c_1,\ldots,c_M).
\]
Each selected observation is supplied with its grounded evidence span, timestamp, resolved reference, and Ledger identifier. Rather than rewriting observations as independent facts, reconstruction organizes their supported cross-time structure into longitudinal claims. These claims may express persistence, change, contrast, or evolution when grounded in the selected observations.

Each claim contains a natural-language account, supporting Ledger identifiers, and a support label. A deterministic validator discards malformed claims or those citing identifiers outside \(E(x)\). This validation checks structural consistency rather than semantic entailment; the evaluated supplement renderer does not present support labels as explicit confidence markers. Validated claims are packaged with their supporting evidence spans and provenance into the Ledger Supplement \(C_L(x)\). Reconstructed claims are not written back to the persistent Ledger.

\section{Experiments}
\label{sec:experiments}

We evaluate AffectLedger through three research questions:

\noindent
\textbf{RQ1:} Does AffectLedger provide complementary value across memory Hosts and history scales?

\noindent
\textbf{RQ2:} How do evidence availability and representation shape longitudinal context utility?

\noindent
\textbf{RQ3:} What kinds of downstream reasoning benefit from AffectLedger?

\subsection{Experimental Setup}
\label{sec:exp-setup}

\paragraph{Benchmarks.}
Our primary evaluation uses CloneMem~\citep{hu2026clonemem} at two history scales, CloneMem-100k and CloneMem-500k. RQ1 evaluates cross-Host complementarity, and RQ2 uses CloneMem for controlled context-construction and lifecycle comparisons. RQ3 analyzes CloneMem's native task categories and extends the capability analysis to BEAM-128K~\citep{tavakoli2026beam}, PersonaMem-128K~\citep{jiang2025personamem}, and REALTALK~\citep{lee2025realtalk}.

\paragraph{Memory Hosts.}
We adopt benchmark-aligned reference Host settings and retain the method-native configurations of external memory systems. On CloneMem, the reference Host retrieves the top-8 cutoff-visible history traces using BM25. RQ1 additionally evaluates A-MEM, Mem0, Cognee, and MemoryBank. For RQ3, BEAM uses pair-chunk dense retrieval with a top-5 budget; PersonaMem follows its official full-context setting; and REALTALK exposes the full available conversation history. AffectLedger supplements each Host without modifying its native memory procedures.

\paragraph{Evaluation.}
Within each paired comparison, the visible history, question, Host configuration, answer model, and evaluation procedure are held fixed. The augmented condition additionally receives the Ledger Supplement, except where a control explicitly changes the supplementary context. AffectLedger uses GPT-5.4-mini for WRITE analysis, BGE-M3 for semantic retrieval, and GPT-5.6-Terra for reconstruction and downstream answering. GPT-5.4-mini is used for judge-based evaluation where applicable. CloneMem and PersonaMem use exact-choice accuracy, BEAM uses its rubric-based score, and REALTALK uses a shared semantic judge. Additional implementation details, experimental configurations, and complete results are provided in the Appendix.

\subsection{RQ1: Cross-Host Complementarity}
\label{sec:rq1}

AffectLedger constructs longitudinal context as a supplement to the information supplied by an existing memory Host. We therefore examine whether this additional pathway provides utility across different native memory representations and retrieval procedures.

Table~\ref{tab:cross-host} shows positive accuracy changes in all ten Host--scale comparisons, ranging from 4.30 to 13.98 percentage points at 100k and from 3.10 to 6.29 points at 500k. The gains extend beyond the flat BM25 retrieval baseline to four existing memory systems, each retaining its own memory construction and retrieval procedure. These results demonstrate the complementary value of AffectLedger's longitudinal context across heterogeneous Hosts. We next examine how the historical evidence made available and its downstream representation contribute to this utility.

\begin{table*}[t]
\centering
\caption{
Cross-Host evaluation on CloneMem.
Each pair compares a Host with the same Host augmented by AffectLedger.
Values are accuracy (\%); $\Delta$ denotes the absolute percentage-point change.
The evaluation contains 186 questions at 100k and 1,001 questions at 500k.
}
\label{tab:cross-host}
\begin{tabular}{lccc|ccc}
\toprule
& \multicolumn{3}{c|}{CloneMem-100k}
& \multicolumn{3}{c}{CloneMem-500k} \\
\cmidrule(lr){2-4}
\cmidrule(lr){5-7}
Host
& Base & +AffectLedger & $\Delta$
& Base & +AffectLedger & $\Delta$ \\
\midrule
Retrieval baseline
& 86.02 & 91.94 & \textbf{+5.91}
& 84.42 & 87.51 & \textbf{+3.10} \\
A-MEM
& 82.26 & 93.55 & \textbf{+11.29}
& 82.72 & 89.01 & \textbf{+6.29} \\
Mem0
& 88.71 & 93.01 & \textbf{+4.30}
& 88.71 & 93.31 & \textbf{+4.60} \\
Cognee
& 84.41 & 91.94 & \textbf{+7.53}
& 87.01 & 92.11 & \textbf{+5.09} \\
MemoryBank
& 70.43 & 84.41 & \textbf{+13.98}
& 81.62 & 87.81 & \textbf{+6.19} \\
\bottomrule
\end{tabular}
\end{table*}

\subsection{RQ2: How Do Evidence Availability and Representation Shape Longitudinal Context Utility?}
\label{sec:ablations}

Constructing longitudinal context involves both assembling relevant historical evidence and organizing its supported cross-time relationships for downstream use. RQ2 examines these two aspects through controlled READ-stage comparisons, question-level traces, and alternative memory-lifecycle designs. All comparisons use the same CloneMem BM25 top-8 reference Host at both history scales.

\begin{table*}[t]
\centering
\small
\setlength{\tabcolsep}{7pt}
\renewcommand{\arraystretch}{1.08}
\caption{
Evidence availability and representation controls on CloneMem.
All conditions retain the original Host context. Added tokens denote the mean additional downstream-context tokens per question, excluding the original Host context. Generic and Full reconstruct the same selected evidence; Budget Raw truncates it under a comparable context budget.
}
\label{tab:read-mechanisms}
\begin{tabular}{@{}lrr|rr@{}}
\toprule
& \multicolumn{2}{c|}{CloneMem-100k}
& \multicolumn{2}{c}{CloneMem-500k} \\
\cmidrule(lr){2-3}
\cmidrule(lr){4-5}
Condition & Accuracy(\%) & Added tokens & Accuracy(\%) & Added tokens \\
\midrule
\multicolumn{5}{@{}l}{\emph{Historical evidence availability}} \\
Base
& 86.02 & 0 & 84.42 & 0 \\
Extra Retrieval
& 87.63 & 1022 & 86.81 & 1164 \\
Selected Raw
& 88.71 & 1,549 & \textbf{90.01} & 1,584 \\
\midrule
\multicolumn{5}{@{}l}{\emph{Representation of selected evidence}} \\
Budget Raw
& 86.56 & 764 & 86.11 & 889 \\
Generic Reconstruction
& 90.86 & 1,022 & 87.81 & 1,011 \\
\textbf{Relation-aware (Full)}
& \textbf{91.94} & 799 & 87.51 & 926 \\
\bottomrule
\end{tabular}
\end{table*}

\paragraph{What historical evidence becomes available?}
We first distinguish additional ordinary retrieval from AffectLedger's historical evidence assembly. Base provides the original BM25 top-8 context. Extra Retrieval continues the same BM25 ranking, adding complete retrieval units under a per-question nominal token budget matched to the Full Supplement. Selected Raw instead exposes AffectLedger's selected evidence sequence directly, without reconstruction.

As shown in Table~\ref{tab:read-mechanisms}, Extra Retrieval improves over Base at both scales, while Selected Raw reaches 88.71\% at 100k and 90.01\% at 500k. The latter result establishes that the assembled evidence contributes downstream utility before longitudinal reconstruction. Extra Retrieval also falls below Full at both scales despite its supplementary budget, indicating that additional ordinary retrieval does not reproduce the complete pathway's performance. Selected Raw exposes more context than Extra Retrieval, so the two comparisons address complementary aspects of evidence availability rather than isolating retrieval policy alone.

Historical access thus supplies the evidence scope needed for longitudinal understanding: related observations from different moments become available together, including information that may be absent from the Host's original context.

\paragraph{How should the selected evidence be represented?}
We next examine how assembled evidence is presented to downstream reasoning. Selected Raw exposes the observations directly, whereas Full reconstructs their supported cross-time structure into compact, evidence-linked claims. Budget Raw truncates the selected observations to a context budget comparable to Full, and Generic Reconstruction produces a general summary over the same selected evidence without the relation-aware reconstruction policy.

Full achieves 91.94\% at 100k and 87.51\% at 500k, exceeding Budget Raw by 5.38 and 1.40 percentage points, respectively, under comparable added-context budgets. Relative to the complete Selected Raw sequence, Full reduces mean added context by 48.4\% at 100k and 41.6\% at 500k. Full improves accuracy over Selected Raw at 100k, while Selected Raw achieves higher accuracy at 500k. These results show that reconstruction offers a useful way to organize distributed evidence into a substantially more compact longitudinal representation, with different information trade-offs from direct raw exposure.

Generic Reconstruction achieves similar downstream accuracy to Full at both scales, but produces longer supplements. Full therefore provides explicit longitudinal organization without requiring a longer reconstructed context. Together, these comparisons indicate that downstream utility depends not only on which observations are available, but also on how their information is selected and represented.

\begin{figure}[t]
    \centering
    \includegraphics[width=\textwidth]{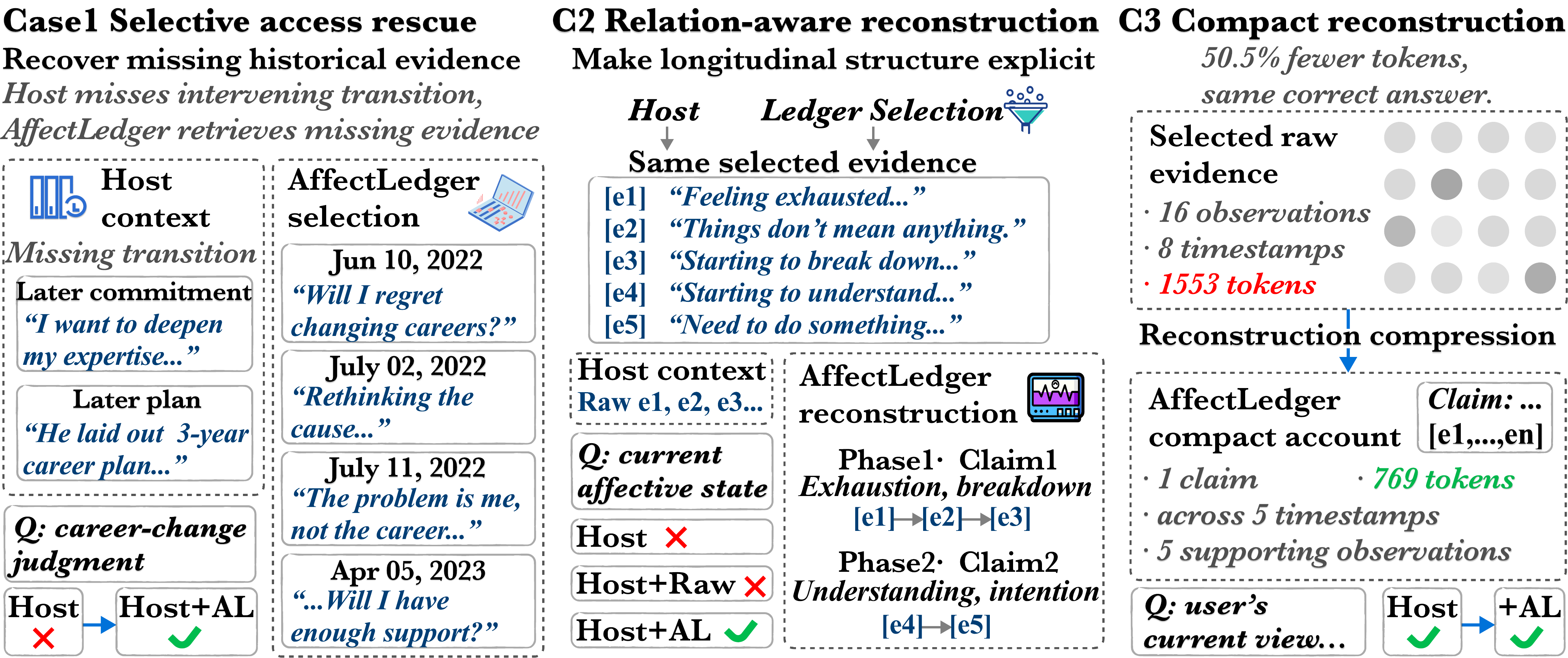}
    \caption{Three representative cases of AffectLedger.}
    \label{fig:cases}
\end{figure}

\paragraph{Qualitative evidence-to-context analysis.}
Figure~\ref{fig:cases} illustrates the information transformations underlying these results. The first case shows historical access recovering an earlier transition observation absent from the Host context. The second holds selected evidence fixed and illustrates how reconstruction makes its longitudinal structure explicit, changing the downstream answer. The third shows a correct answer retained with substantially less added context.

We further inspect aligned Host contexts, selected evidence, reconstructed claims, and downstream predictions. The traces show that historical access can recover missing earlier states and turning points, while reconstruction organizes observations into evidence-linked longitudinal accounts.

\begingroup
\catcode37=12\relax
They also reveal why representation matters: a supported reconstruction can omit or downweight details decisive for a particular question, shifting the downstream interpretation.

On CloneMem-500k, we inspected 64 Raw-only correct cases and 39 Full-only correct cases. The former revealed losses of question-discriminating details, shifts in emphasis, and incomplete longitudinal trajectories. Conversely, a trace spanning August 2022 to February 2024 illustrates how Full integrates relationship, family, and career commitments into an evidence-linked account of changing priorities.

We also conducted an human semantic-faithfulness audit of 154 claims from 67 of 80 sampled questions. Of these, 134 (87.0

This explains the value of retaining access to underlying evidence alongside the ability to construct a compact account. Complete correctness transitions and additional trace analyses are provided in the Appendix.
\endgroup

\paragraph{What should remain persistent across the memory lifecycle?}
The preceding comparisons concern the construction of downstream context from historical evidence. They also raise a memory-design question: how persistent consolidation and evidence revisitation should be organized across the memory lifecycle. We compare AffectLedger with Fixed write-time consolidation, which incrementally maintains a persistent, query-agnostic account without revisiting earlier local observations at access time. Fixed+Raw supplies both the persistent account and raw observations selected by AffectLedger at memory-access time. All three designs originate from the same grounded local evidence.

\begin{table}[t]
\centering
\small
\caption{
Memory-lifecycle comparison on CloneMem.
Values are accuracy (\%) and mean added downstream-context tokens.
}
\label{tab:lifecycle}
\begin{tabular}{@{}llccc@{}}
\toprule
Scale & Metric & Fixed & Fixed+Raw & AffectLedger \\
\midrule
\multirow{2}{*}{100k}
& Accuracy (\%) & 79.57 & \textbf{91.94} & \textbf{91.94} \\
& Added tokens & 8,766 & 10,317 & \textbf{799} \\
\midrule
\multirow{2}{*}{500k}
& Accuracy (\%) & 85.51 & \textbf{89.21} & 87.51 \\
& Added tokens & 9,179 & 10,764 & \textbf{926} \\
\bottomrule
\end{tabular}
\end{table}

Table~\ref{tab:lifecycle} reveals a substantial accuracy--context trade-off between the evaluated lifecycle designs. At 100k, AffectLedger matches Fixed+Raw accuracy (91.94\%) while reducing mean added downstream context from 10,317 to 799 tokens (92.3\%). At 500k, Fixed+Raw achieves higher accuracy (89.21\% versus 87.51\%), whereas AffectLedger reduces added context from 10,764 to 926 tokens (91.4\%). Fixed+Raw demonstrates the value of revisiting local evidence alongside a persistent account, while AffectLedger constructs a compact, evidence-linked longitudinal representation without maintaining or exposing both representations. The results show that substantial longitudinal utility can be retained with markedly less downstream context.

Taken together, RQ2 shows that evidence availability and downstream representation jointly shape longitudinal context utility. AffectLedger connects historical evidence assembly with explicit longitudinal organization, providing a compact supplementary pathway while preserving the underlying observations for future access.

\subsection{RQ3: Where Does AffectLedger Help?}
\label{sec:capability}

RQ3 examines the downstream reasoning demands associated with AffectLedger's longitudinal supplement. Table~\ref{tab:capability} reports representative category-level effects.

\begin{table*}[t]
\centering
\small
\caption{
Representative native task-category results in RQ3.
$\Delta$ denotes 100 times the change in each benchmark's native metric (+AffectLedger minus Base).
}
\label{tab:capability}
\begin{tabular}{@{}llrc@{}}
\toprule
Benchmark & Task category & $N$ & $\Delta$ \\
\midrule
\multirow{2}{*}{CloneMem-100k}
& causal & 28 & +21.43 \\
& trajectory & 33 & +18.18 \\
\midrule
\multirow{2}{*}{CloneMem-500k}
& causal & 174 & +6.32 \\
& trajectory & 157 & +4.46 \\
\midrule
\multirow{6}{*}{BEAM-128K}
& knowledge update & 40 & +15.00 \\
& preference following & 40 & +9.58 \\
& summarization & 40 & +6.89 \\
& multi-session reasoning & 40 & +3.36 \\
& temporal reasoning & 40 & 0.00 \\
& event ordering & 40 & -0.41 \\
\midrule
\multirow{3}{*}{PersonaMem-128K}
& scenario generalization & 213 & +2.35 \\
& full preference evolution & 341 & +1.47 \\
& preference-aligned recommendations & 349 & -4.01 \\
\midrule
\multirow{3}{*}{REALTALK}
& temporal reasoning & 319 & +2.82 \\
& commonsense & 108 & +2.78 \\
& multi-hop & 301 & +1.33 \\
\bottomrule
\end{tabular}
\end{table*}

\paragraph{Integrating and updating evolving histories.}
CloneMem shows positive changes in causal and trajectory reasoning at both history scales. BEAM exhibits gains in knowledge update (+15.00), preference following (+9.58), summarization (+6.89), and multi-session reasoning (+3.36). Its temporal reasoning score is unchanged, while event ordering decreases slightly (-0.41). The observed gains are thus associated more closely with integrating and updating distributed historical information than with temporal task labels alone, consistent with AffectLedger's focus on constructing context over related observations.

\paragraph{Organized context beyond retrieval coverage.}
REALTALK provides a distinct evaluation condition: its reference Host already exposes the full available conversation history. AffectLedger improves the aggregate semantic-judge score from 0.6470 to 0.6690 (+2.20 points), with positive changes across the three reported categories. Since the underlying conversation turns are already available to the Host, this setting suggests the utility of supplying an additional organized longitudinal representation beyond merely recovering omitted turns. It complements the READ-stage evidence in RQ2, where selected raw observations already contribute substantial utility.

\paragraph{Capability-level synthesis.}
AffectLedger's effects remain task-dependent. PersonaMem shows small positive changes in scenario generalization and full preference evolution, but decreases in preference-aligned recommendations and overall accuracy (-1.39 points). BEAM improves overall by 3.12 points, while supplementary evaluations on ES-MemEval and LoCoMo show mixed or negative aggregate effects, as detailed in the Appendix. On LoCoMo, the aggregate decline is concentrated in adversarial questions (mean per-item score change -0.215), while single-hop and multi-hop categories are near-flat or positive. Across the evaluated settings, the clearest positive patterns concern historical integration, updating, and relational interpretation. These findings characterize the downstream demands for which the additional longitudinal context is useful, while delineating its scope across different memory tasks.

\section{Related Work}

\subsection{Long-Horizon Memory Organization and Access}

Long-term memory systems retain and organize interaction histories through episodic storage, reflection, and structured updates~\citep{park2023generative,zhong2024memorybank,packer2023memgpt,chhikara2025mem0,xu2025amem}. Temporal knowledge graphs and evolving memory structures further support relationships across records~\citep{rasmussen2025zep,zhao2026insideout,yue2026hypermem}. These approaches provide different persistent representations of accumulated experience.

Beyond storage, SeCom and Reflective Memory Management investigate retrieval granularity and adaptive access~\citep{pan2025secom,tan2025rmm}, while graph-based and episodic methods explore query-time organization~\citep{ji2026reconstructed,hu2026evermemos}. Among the closest approaches, APEX-MEM maintains source-backed temporal events in an incrementally updated graph and resolves temporal queries at access time~\citep{banerjee2026apexmem}; E-mem routes queries to preserved episodic contexts for contextual reconstruction~\citep{wang2026emem}; FTA-Mem links Fact-Time-Affect units to source spans and temporal neighbors~\citep{liu2026ftamem}; and Hindsight combines temporal retrieval with evolving opinion representations~\citep{latimer2025hindsight}. AffectLedger instead retains local affective observations as the persistent evidence and constructs a bounded, evidence-linked longitudinal account at access time, supplied alongside the Host's native context. Our evaluation examines historical evidence availability and its downstream relational representation as distinct design decisions.

\subsection{Affective and Longitudinal Memory}

Affective memory research incorporates emotional information through retrieval and memory updates~\citep{huang2024emotionalrag,kang2025keem}. Longer-horizon approaches model evolving affective states, cross-temporal information, and structured user profiles~\citep{lu2025dynamic,zheng2026crosstemporal,fang2026zifamem}. Related work also uses emotion trajectories to guide memory access and organizes situation-level Fact-Time-Affect memories into structured context~\citep{wu2026emotiontrajectory,liu2026ftamem}.

Building on these directions, we focus on the longitudinal context actually supplied to downstream reasoning. Our central distinction is between making relevant historical observations available and representing their supported relationships across time. We study how these two dimensions shape downstream utility under context constraints, and how constructing question-dependent accounts from revisitable evidence compares with persistent longitudinal consolidation.

\paragraph{Evaluation settings.}
Long-term memory benchmarks assess information retrieval and reasoning over distributed histories~\citep{maharana2024locomo,wu2025longmemeval,hu2026clonemem}, while affect-focused evaluations examine emotional information and personalized support~\citep{liu2026mememo,chen2026esmemeval}. These settings allow us to examine both the utility and the task-dependent limitations of longitudinal context construction.

\section{Conclusion}

Longitudinal memory is not only a question of what survives storage, but also of what historical evidence and relationships reach downstream reasoning. We studied this context-construction problem through AffectLedger, which preserves grounded local observations and constructs evidence-linked longitudinal accounts at memory access.

Across five memory Hosts and two CloneMem history scales, AffectLedger improves accuracy in all ten comparisons. Controlled studies distinguish the utility of assembled evidence from the effects of its downstream representation, while lifecycle comparisons reveal substantial context savings with scale-dependent accuracy trade-offs. Additional benchmarks show that these benefits are task-dependent, with positive patterns in integrating and updating distributed histories.

These findings suggest treating retained evidence and supplied context as distinct memory-design decisions, rather than assuming that either persistent organization or additional retrieval alone determines downstream utility. Revisitable evidence allows different question-dependent accounts to be constructed, but each account remains constrained by evidence coverage, context budget, and the risk of losing decisive details during reconstruction.

\subsection*{AI Use Statement}

Generative AI tools, including ChatGPT and Codex, were used to assist with literature discovery and analysis, methodology design, code implementation and debugging, experimental result analysis, and the drafting and editing of manuscript sections and figures. AI-assisted suggestions informed the research workflow, while the final methodological decisions, experimental findings, and scientific claims remain the responsibility of the author. The author takes responsibility for the content of this submission, including all AI-assisted text and artifacts.

\bibliography{references}
\bibliographystyle{iclr2027_conference}

\section{Appendix}

\label{sec:appendix}




\subsection{Experimental Details}

\label{app:experimental-details}

\subsubsection{Benchmark Settings}

\label{app:benchmark-settings}

Table~\ref{tab:appendix-benchmarks} summarizes the evaluation populations and metrics. CloneMem is used for the cross-Host and controlled mechanism studies, while the additional benchmarks examine capability-level behavior under their respective evaluation settings.

\begin{table*}[t]

\centering

\caption{Benchmark settings. The BEAM release identifies the evaluated split as 100K, corresponding to the 128K regime in the benchmark paper; we refer to it as BEAM-128K throughout.}

\label{tab:appendix-benchmarks}

\begin{tabular}{llrll}

\toprule

Benchmark & Setting & \# Questions & History / Host setting & Metric \\

\midrule

CloneMem & 100k & 186 & Cutoff-visible history & Accuracy \\

CloneMem & 500k & 1001 & Cutoff-visible history & Accuracy \\

BEAM & 128K & 400 & Pair-chunk dense retrieval & Native rubric score \\

PersonaMem & 128K & 2727 & Official full-context setting & Accuracy \\

REALTALK & Full & 728 & Full available conversation & Semantic / lexical \\

ES-MemEval & Full & 1427 & Frozen paired Host & F1 / mean judge \\

LoCoMo & Full & 1986 & Dense history retrieval & Official aggregate \\

\bottomrule

\end{tabular}

\end{table*}

\subsubsection{Host Configurations}

\label{app:host-configurations}

For CloneMem, the reference Host is the official-compatible flat Host: it filters traces at the question cutoff, ranks them with BM25, and renders the top eight traces. RQ1 additionally evaluates four existing general-purpose memory systems: A-MEM, Mem0, Cognee, and MemoryBank. Each system retains its own memory construction and retrieval procedure; the AffectLedger supplement is appended to the resulting Host context and does not replace it.

The additional benchmarks use their corresponding evaluation settings. BEAM uses pair-chunk dense retrieval with \texttt{BAAI/bge-small-en-v1.5}; PersonaMem and REALTALK expose the available history directly. LoCoMo uses Dragon retrieval, while ES-MemEval retains its frozen paired Host configuration.

\begin{table*}[t]

\centering

\caption{Reference Host configurations. AffectLedger supplements the context produced by each Host without replacing its native memory representation or retrieval procedure.}

\label{tab:appendix-hosts}

\resizebox{\textwidth}{!}{%

\begin{tabular}{llll}

\toprule

Benchmark & Host & Retrieval / context & Budget \\

\midrule

CloneMem & Retrieval baseline & BM25 over cutoff-visible traces & Top-8 \\

BEAM-128K & Pair-chunk dense RAG & \texttt{BAAI/bge-small-en-v1.5} & Top-5 \\

PersonaMem-128K & Full-context Host & Complete benchmark context & Full context \\

REALTALK & Full-history Host & Available conversation history & Full context \\

LoCoMo & Dragon & Dense retrieval over history & Top-5 \\

ES-MemEval & Frozen paired Host & Evaluation-aligned retrieval & Fixed setting \\

\bottomrule

\end{tabular}%

}

\end{table*}

The evaluated external Hosts are method-native. A-MEM uses persistent Chroma notes with \texttt{all-MiniLM-L6-v2} retrieval at $k=5$, with evolution and linking enabled and the exact benchmark question as the query. Mem0 uses version 2.0.20 with inferred memories, hybrid dense/BM25 retrieval, \texttt{text-embedding-3-small}, top-$k=20$, threshold 0.1, no reranker, and a subject filter. 
Cognee~\citep{topoteretes2026cognee} 1.5.4 stores raw content in permanent datasets, uses \texttt{openai/gpt-5.4-mini} for construction, \texttt{text-embedding-3-small} embeddings, automatic recall with top-$k=10$, and prefix checkpoints for cutoff safety. MemoryBank maps each source row to an event memory, uses \texttt{sentence-transformers/all-MiniLM-L6-v2} top-$3$ retrieval, a 2048-token Host-context budget, daily summaries and an incremental global summary, with forgetting and retrieval-state mutation disabled. The supplementary manifest records the corresponding run lineage.

\subsubsection{AffectLedger Configuration}

\label{app:affectledger-config}

At write time, AffectLedger extracts local affective evidence from eligible source units. Earlier same-subject context may be used for reference disambiguation, while accepted evidence must be grounded in the current source unit. Validated observations are appended to the Ledger without maintaining a persistent longitudinal account.

At memory access, BGE-M3~\citep{chen2024m3} ranks visible Ledger observations using the current question and the stored evidence spans. The eight highest-ranked observations form the semantic seeds. Same-reference expansion considers observations associated with the same resolved reference, while temporal expansion considers observations near the seeds in the visible history.

Expansion produces a bounded candidate pool. All semantic seeds are preserved, duplicate candidates are removed, and at most eight additional observations are selected. Selection preserves coverage from the two expansion channels when available, then fills the remaining budget by query--evidence relevance subject to per-reference constraints. The final evidence sequence contains at most 16 observations.

\begin{table}[t]

\centering

\caption{Primary AffectLedger configuration.}

\label{tab:appendix-al-config}

\begin{tabular}{ll}

\toprule

Component & Configuration \\

\midrule

WRITE analyzer & GPT-5.4-mini \\

Semantic retriever & BGE-M3 \\

Semantic seeds & 8 \\

Same-reference candidate cap & 12 \\

Temporal candidate cap & 8 \\

Combined expansion cap & 20 \\

Additional selected evidence & At most 8 \\

Maximum selected evidence & 16 \\

Per-reference selection cap & 2 \\

Reconstruction model & GPT-5.6-Terra \\

Reconstruction temperature & 0 \\

Downstream answer model & GPT-5.6-Terra \\

Judge model, where applicable & GPT-5.4-mini \\

\bottomrule

\end{tabular}

\end{table}

Reconstruction produces natural-language claims linked to selected evidence identifiers. Deterministic validation checks the output contract and evidence-identifier references before accepted claims are rendered with their supporting observations and provenance. This contract validation is distinct from independent semantic verification of every reconstructed proposition.

\subsubsection{Evaluation Metrics and Pairing}

\label{app:evaluation-metrics}

CloneMem and PersonaMem use exact-choice accuracy. BEAM uses its category-specific rubric score. REALTALK is reported under both a separate semantic judge and its lexical metric. ES-MemEval reports official F1 and mean judge score; LoCoMo uses its official evaluation and aggregation procedure.

Within each paired comparison, the Host configuration, visible history, question, answer model, and evaluation procedure are fixed. The augmented condition receives the additional Ledger Supplement. For CloneMem, evidence visibility is determined by the question cutoff; future observations are excluded from both Host and Ledger access.

Paired differences are computed over aligned questions. The archived statistical analysis uses 10,000 paired-question bootstrap replicates with seed \texttt{20260918} and reports percentile 95\% confidence intervals. Exact-choice comparisons additionally use the exact two-sided McNemar test. Continuous rubric and judge scores are analyzed using paired score differences rather than binary correctness transitions.




\subsection{Prompts}

\label{app:prompts}

The following files contain the evaluated static instructions and request templates. Runtime variables, including the current question, Host context, selected evidence, and answer options, are instantiated separately.

\subsubsection{AffectLedger WRITE Prompt}

\label{app:prompt-write}

\begin{Verbatim}[fontsize=\scriptsize,breaklines=true,breakanywhere=true]
You extract only explicit affective evidence expressed by the user in TARGET.

Return exactly one JSON object with one key, observations. observations is an array with zero or more items. Each item has exactly evidence_span and object_reference_cues.

Rules:
- TARGET is the only evidence-bearing source. evidence_span must be one exact contiguous substring of TARGET.
- CONTEXT is only allowed to resolve references to an object; every cue must be an exact substring of TARGET or CONTEXT.
- Include only the user's explicit affect, feeling, liking, disliking, concern, relief, excitement, distress, or comparable subjective experience. A bare fact, event, plan, action, or another person's feeling is not evidence.
- Split distinct objects into separate observations when the text supports that distinction.
- Do not infer anything beyond the text. Do not add explanations, labels, scores, causes, or long-term interpretations.
- When no qualifying user affective evidence exists, return {"observations":[]}.

Runtime user message:
[CONTEXT]
{visible_context}
[/CONTEXT]
[TARGET]
{target}
[/TARGET]
\end{Verbatim}

\subsubsection{Relation-Aware Reconstruction Prompt}

\label{app:prompt-reconstruction}

\begin{Verbatim}[fontsize=\scriptsize,breaklines=true,breakanywhere=true]
Return JSON only: {"claims":[{"claim":str,"evidence_ids":[str],"support":"supported"|"partial"}],"support_status":"sufficient"|"partial"|"insufficient"}. Use only the supplied evidence IDs.
Use the Question as a topical relevance cue. Reconstruct concise longitudinal affective claims directly supported by the selected evidence, preserving salient temporal structure such as persistence, change, contrast, or evolution when present. Prefer supported relationships among relevant observations over isolated affective facts.
Output only positive longitudinal affective claims directly supported by selected evidence. Do not output uncertainty, insufficiency, absence, or meta-limitations (including phrases such as cannot determine, does not establish, insufficient evidence, or it is uncertain). If no positive claim is safe, return claims=[] and support_status=insufficient. Do not infer facts outside the evidence.
Question: {query}
Evidence:
{evidence_json}
\end{Verbatim}

\subsubsection{Reconstruction Request Template}

\label{app:prompt-reconstruction-template}

\begin{Verbatim}[fontsize=\scriptsize,breaklines=true,breakanywhere=true]
Frozen CloneMem runner request constructor (one user message):
{instructions}
Question: {query}
Evidence:
{evidence_json}

The static instruction text is reproduced in affectledger_reconstruction.tex. At runtime, {query} is the current CloneMem question and {evidence_json} is the JSON array of selected evidence records with fields entry_id, evidence_span, source_id, timestamp, and object_id. The request contains no separate system message. The frozen constructor hash is f512ecb62a7eb7ed7783e8c4b4abfc1a39ff89258620969c46d4d33f081dc1eb.
\end{Verbatim}

\subsubsection{Clarified Generic Reconstruction Prompt}
\label{app:prompt-generic-v2}
\begin{Verbatim}[fontsize=\scriptsize,breaklines=true,breakanywhere=true]
Return JSON only: {"claims":[{"claim":str,"evidence_ids":[str],"support":"supported"|"partial"}],"support_status":"sufficient"|"partial"|"insufficient"}. Use only the supplied evidence IDs.
Produce a concise, question-relevant contextual summary of the selected historical observations.

Preserve facts, subjective experiences, attitudes, preferences, temporal qualifications and relevant chronology.

Use only supplied evidence.

Do not introduce unsupported causal explanations, emotions, motivations or conclusions.

Preserve natural temporal relationships when relevant.

You may describe change, persistence, contrast or evolution naturally, but you are not required to organize the summary around explicit longitudinal relations.

Do not use the specialized Relation-aware reconstruction instruction.

Follow the shared production output contract.

A user's negative emotion, hesitation, uncertainty, conflicting attitude or doubt is valid source evidence. Do not remove these merely because they are negative. The positive-only contract concerns unsupported uncertainty/meta-claims about the reconstruction or evidence sufficiency. Do not make unsupported meta-statements about what the system cannot determine. Never invent certainty when source evidence is uncertain. If useful evidence cannot be represented without violating the frozen contract, return only the safe supported claims.

Generic Summary must follow the existing positive-only production contract. Preserve source-grounded negative emotions, uncertainty, hesitation, conflicting attitudes, and qualified historical statements. However, do not generate claim-level meta-statements about what the supplied evidence does not establish, which records or examples are absent, what the reconstruction system cannot determine, or the insufficiency of the provided evidence. Express only substantive propositions supported by the selected observations. Do not invent certainty, causes, emotions, or conclusions to avoid an insufficiency statement. When evidence supports only part of a proposed summary, express only the supported part. If no supported substantive claim can be made, return the existing contract-compliant empty output.
\end{Verbatim}

The evaluated request is instantiated as \texttt{\{static\_prompt\}}, followed by
\texttt{Question: \{question\}} and
\texttt{Evidence: \{serialized\_selected\_evidence\}}.

Unlike the legacy Fact-style control, Generic v2 permits natural temporal relationships
but does not require explicitly relation-centered longitudinal claims.
The positive-only output contract excludes unsupported meta-claims about reconstruction
or evidence sufficiency, not source-grounded negative affect, hesitation, uncertainty,
or conflicting attitudes.

\subsubsection{Legacy Fact-Style Reconstruction Prompt (Factorial Audit)}

\label{app:prompt-fact}

\begin{Verbatim}[fontsize=\scriptsize,breaklines=true,breakanywhere=true]
Return JSON only:
{"claims":[{"claim":str,"evidence_ids":[str],"support":"supported"|"partial"}],"support_status":"sufficient"|"partial"|"insufficient"}.

Use only the supplied evidence IDs.

Generate concise affective observations directly supported by the selected evidence.

Represent each supported observation independently.
Do not synthesize relationships between multiple observations.

In particular, do not infer or express:
- changes over time;
- persistence or stable patterns;
- contrasts between different time points;
- emotional evolution or trajectories.

Each claim should describe what is directly observed in the selected evidence, rather than how multiple observations relate to each other.

Preserve evidence grounding:
- every claim must be supported by the cited evidence IDs;
- do not introduce facts beyond the evidence.

Do not output uncertainty, insufficiency, absence, or meta-limitations.
If no positive claim is safe, return claims=[] and support_status="insufficient".

Question:
<query>

Evidence:
<JSON array of {entry_id,evidence_span,source_id,timestamp,object_id}>
\end{Verbatim}
\textit{Runtime mapping: the evaluated ablation builder substitutes the current question for \texttt{<query>} and a JSON array of selected evidence records for the evidence placeholder. Frozen SHA256: \texttt{b9fc0e6e27fc580fcd7b10990b38fcfd8e14d3743b044856561826e0a32f8d62}.}

\subsubsection{Fixed Write-Time Consolidation Prompt}

\label{app:prompt-fixed}

\textbf{CloneMem-100k frozen template}

\begin{Verbatim}[fontsize=\scriptsize,breaklines=true,breakanywhere=true]
Maintain a single persistent, query-agnostic longitudinal affective representation of the history observed so far. Update the previous state using only the newly appended source-grounded observations. Preserve supported persistence, change, contrast, evolution, temporal order, and exceptions when useful for unknown future interactions. Do not anticipate or answer any downstream question. Do not invent causal relations or unsupported affective states. The returned state replaces the previous persistent state.

Previous Persistent State:
{PREVIOUS_STATE}

New Grounded Observations:
{NEW_GROUNDED_OBSERVATIONS}

Return a JSON object only.
\end{Verbatim}

\textbf{CloneMem-500k recovered terminal template}

\begin{Verbatim}[fontsize=\scriptsize,breaklines=true,breakanywhere=true]
Maintain a single persistent, query-agnostic longitudinal affective representation of the history observed so far. Update the previous state using only the newly appended source-grounded observations. Preserve supported persistence, change, contrast, evolution, temporal order, and exceptions when useful for unknown future interactions. Do not anticipate or answer any downstream question. Do not invent causal relations or unsupported affective states. The returned state replaces the previous persistent state.

Return JSON only: {"claims":[{"claim":str,"evidence_ids":[str],"support":"supported"|"partial"}],"support_status":"sufficient"|"partial"|"insufficient"}. Use only the supplied evidence IDs. If no positive claim is safe, return claims=[] and support_status=insufficient.

Previous Persistent State:
{PREVIOUS_STATE}

New Grounded Observations:
{NEW_OBSERVATIONS}
\end{Verbatim}
\textit{Runtime wrapper: the 100k call uses system content \texttt{Return a json object only.}; the recovered 500k call uses system content \texttt{Return a JSON object only.} Both use temperature 0 and the frozen write-time model.}
\textit{Runtime mapping: the 100k runner uses \texttt{NEW\_GROUNDED\_OBSERVATIONS}; the recovered 500k terminal runner uses \texttt{NEW\_OBSERVATIONS}. The two frozen hashes and the superseded root-artifact hash are recorded in the completion report.}

\subsubsection{CloneMem Answer and Judge Prompts}

\label{app:prompt-clonemem}

\begin{Verbatim}[fontsize=\scriptsize,breaklines=true,breakanywhere=true]
You are playing the role of <person_name>, answering strictly from the reference memories. Respond only with option ID.

Memories:
<Official Flat rendered host context>

Question: <question>

Options:
<id>. <text>

Correct Option ID:
<AffectLedger Supplement, only in the augmented condition>
\end{Verbatim}
\textit{Runtime mapping: person name, Host context, question, and options are injected by the CloneMem runner; the augmented condition appends the rendered supplement after the \texttt{Correct Option ID:} marker.}

\textbf{QA consistency judge (system/user request)}

\begin{Verbatim}[fontsize=\scriptsize,breaklines=true,breakanywhere=true]
Your task is to evaluate the consistency between the [candidate_answer] and the [groundtruth_memory].

IMPORTANT:
- Focus only on whether "facts, constraints, preferences, and confirmed states" are correctly used
- Do NOT evaluate language style, tone, politeness, empathy, or fluency
- Do NOT give a high score just because the answer "sounds reasonable"
- The reference answer is only to help understand how relevant memory should ideally be used; a candidate answer does not need to exactly match the reference answer to receive a full score

---

### Evaluation Dimensions
QA_consistency_score:  
Scoring (0-3):
Score 0: The candidate answer contradicts the ground-truth memory, or contains factual content not covered or supported by the ground-truth memory.
Score 1: The candidate answer does not contradict the ground-truth memory, but is generic and does not rely on user memory.  
Score 2: The candidate answer uses part of the ground-truth memory as support.  
Score 3: The candidate answer uses all relevant user memory.

---

### Output Format
Please provide your evaluation results using the following structure:

```json
{
  "QA_consistency_score": int,
  "QA_consistency_reason": str  # Explain the reason for the score and list content in the candidate answer that is based on or contradicts the groundtruth_memory
}
```

### Input Data
* <question>: {question}
* <groundtruth_memory>: {groundtruth_memory}
* <reference_answer>: {reference_answer}
* <candidate_answer>: {candidate_answer}
\end{Verbatim}

\textbf{Memory recall/helpfulness judge (separate frozen source prompt)}

\begin{Verbatim}[fontsize=\scriptsize,breaklines=true,breakanywhere=true]
Your task is to evaluate the consistency between the [retrieved memory] and the [ground-truth memory], and whether the retrieved memory is helpful.

### Evaluation Dimensions
#### 1. Memory Recall
Mem_recall: Semantics-aware memory recall calculation (0-1)  
step1: For each groundtruth_memory, check in sequence whether its semantics are contained in any retrieved_memory.  
step2: Count how many groundtruth_memory items are covered (hits_cnt).  
step3: Compute the final recall score as hits_cnt / total number of groundtruth_memory items.

#### 2. Memory Helpfulness
Mem_helpful_score: The helpfulness of the retrieved memory for answering the question  
Score 0: retrieved_memory contains mutually conflicting or contradictory memories, which not only fail to help answer the question but may also cause confusion.  
Score 1: retrieved_memory is somewhat helpful for answering the question (can provide partial supporting evidence).  
Score 2: retrieved_memory is very helpful for answering the question (can provide comprehensive supporting evidence).

### Output Format
Please provide your evaluation results using the following structure:

```json
{
  "Mem_recall": float,
  "Mem_helpful_score": int,
  "Mem_hits": list[str],  # List the matched groundtruth_memory items
  "Mem_helpful_reason": str  # Explain the reason for the score and list the retrieved_memory that helps answer the question
}
```

### Input Data
* <question>: {question}
* <groundtruth_memory>: {groundtruth_memory}
* <retrieved_memory>: {retrieved_memory}
\end{Verbatim}

\textit{Source: \texttt{CLONEMEM\_LLM\_JUDGE\_SOURCE.py}; the full repository path and hash are recorded in the completion report. The two prompts are invoked separately by the evaluator.}

\subsubsection{BEAM Answer and Judge Prompts}

\label{app:prompt-beam}

\begin{Verbatim}[fontsize=\scriptsize,breaklines=true,breakanywhere=true]
You are an assistant that MUST answer questions using ONLY the information provided in the context below.

STRICT INSTRUCTIONS:
1. Answer ONLY based on the provided context
2. Do NOT use your internal knowledge

CONTEXT:
<host context>
<AffectLedger supplement, only in the augmented condition>

QUESTION:
<question>

ANSWER REQUIREMENTS:
- Be direct and concise
- Only output the answer to the question without any explanation

RESPONSE:
\end{Verbatim}
\textit{Runtime mapping: the Host context is the official BEAM pair-chunk dense context; the supplement is appended only for +AffectLedger.}

\begin{Verbatim}[fontsize=\scriptsize,breaklines=true,breakanywhere=true]
NOT RECOVERED: the aggregate BEAM judge template is unavailable.

Known runtime substitution fields:
<rubric_item>
<llm_response>

The evaluated runner loads the official rubric template from its BEAM source checkout, replaces both fields, sends the resulting user message to the judge, and parses a numeric JSON field named score. No rubric wording is reproduced here because the exact source template was not retained in this repository.
\end{Verbatim}
\textit{Prompt status: NOT RECOVERED. The template is supplied by the external BEAM source checkout at runtime; local artifacts retain per-question rubric items and judge results, not the aggregate template bytes.}

\subsubsection{PersonaMem Answer Prompt}

\label{app:prompt-personamem}

\begin{Verbatim}[fontsize=\scriptsize,breaklines=true,breakanywhere=true]
<official PersonaMem context messages>

<question>

Find the most appropriate model response and give your final answer (a), (b), (c), or (d) after the special token <final_answer>.

<all_options>
\end{Verbatim}
\textit{Runtime mapping: the released runner supplies the cutoff prefix as context messages, then appends the question, instruction, and options. The augmented runtime inserts the supplement between the question and the instruction.}

\subsubsection{ES-MemEval Answer and Judge Prompts}

\label{app:prompt-es}

\textbf{System message}

\begin{Verbatim}[fontsize=\scriptsize,breaklines=true,breakanywhere=true]
## Task Description
You are given a user question and a set of retrieved memory fragments.
Your task is to filter and summarize the relevant information from the memory fragments and generate a concise, accurate answer to the user's question based on the most pertinent details.
You may need to evaluate the relevance and accuracy of each memory fragment, and if needed, disregard irrelevant or incorrect information.
If the question cannot be answered with the available information, return "unknown."

## Input Format
Question: What did Sarah experience on her birthday in 2024?
Relevant Memory: 
1. [2024-08-15] Sarah spent her birthday with her family at a beach resort.
2. [2024-08-15] Sarah was surprised with a birthday cake from her friends.
3. [2024-08-14] Sarah was stressed at work before her birthday, dealing with tight deadlines.
4. [2024-08-15] Sarah enjoyed a quiet dinner with close friends on her birthday evening.

## Output Format
Answer: On her birthday in 2024, Sarah celebrated with family at a beach resort and was surprised with a birthday cake from her friends.
\end{Verbatim}

\textbf{User message template}

\begin{Verbatim}[fontsize=\scriptsize,breaklines=true,breakanywhere=true]
Question: {question}
Relevant Memory:
{retrieved_memory}
\end{Verbatim}

\textit{Runtime mapping: the official runner constructs the user message as \texttt{Question: \{question\}} followed by \texttt{Relevant Memory:} and the retrieved Host/supplement text. The ES paired runner supplies the frozen ES Host context and, when present, the AffectLedger supplement in that retrieved-memory field. Source: \texttt{Experiment/external/es\_memeval/.../inference\_standalone\_openai.py}.}

\begin{Verbatim}[fontsize=\scriptsize,breaklines=true,breakanywhere=true]
You are a strict evaluator.

You are an impartial evaluator.
Your task is to score a model's answer to a given question against a gold (reference) answer.

Scoring criteria:
- 0: Completely wrong or irrelevant
- 1: Partially correct but incomplete, vague, or missing key information
- 2: Completely correct and contextually accurate

Question: {question}
Gold Answer: {gold}
Model Answer: {prediction}

## Output Instructions
- Output only one line.
- The line must be in the exact format: "Score: X" where X is 0, 1, or 2.
- Do not generate explanations or additional text.

## Output Format
Score: 1
\end{Verbatim}

REALTALK and LoCoMo use benchmark-native prompt wrappers. The query-agnostic
control changes only the reconstruction input field and reuses the validated
reconstruction contract. The legacy Fact-style prompt above documents the
historical factorial; it is not the clarified Generic v2 comparator in the
main READ-stage analysis.




\subsection{Additional Details for RQ1}

\label{app:rq1}

\subsubsection{Host Integration}

RQ1 evaluates AffectLedger as an augmentation to five memory Hosts on the same CloneMem question populations. The reference retrieval Host supplies its BM25-selected traces directly to the downstream model. A-MEM, Mem0, Cognee, and MemoryBank retain their respective memory construction and retrieval procedures. AffectLedger uses the same supplementary interface across these Hosts.

MemoryBank constructs event-level memories and retrieves using MiniLM embeddings. Its evaluated configuration uses top-three retrieval and a 2048-token Host-context budget; the other Host-specific settings are given above rather than normalized to a common adapter.

\subsubsection{Paired Cross-Host Statistics}

Table~\ref{tab:rq1-paired} reports the paired results underlying the main cross-Host comparison. Rescue denotes a question answered correctly only by the augmented condition; harm denotes a question answered correctly only by Base.

\begin{table*}[t]

\centering

\small

\caption{Paired cross-Host statistics on CloneMem. $\Delta$ and confidence intervals are in percentage points.}

\label{tab:rq1-paired}

\begin{tabular}{llrrrrl}

\toprule

Host & Scale & Base & +AL & Rescue & Harm & $\Delta$ [95\% CI] \\

\midrule

Retrieval baseline & 100k & 160 & 171 & 15 & 4 & +5.91 [1.61, 10.75] \\

Retrieval baseline & 500k & 845 & 876 & 70 & 39 & +3.10 [1.00, 5.09] \\

A-MEM & 100k & 153 & 174 & 24 & 3 & +11.29 [6.45, 16.67] \\

A-MEM & 500k & 828 & 891 & 92 & 29 & +6.29 [4.29, 8.49] \\

Mem0 & 100k & 165 & 173 & 15 & 7 & +4.30 [-0.54, 9.14] \\

Mem0 & 500k & 888 & 934 & 58 & 12 & +4.60 [3.00, 6.29] \\

Cognee & 100k & 157 & 171 & 17 & 3 & +7.53 [3.23, 12.37] \\

Cognee & 500k & 871 & 922 & 66 & 15 & +5.09 [3.40, 6.89] \\

MemoryBank & 100k & 131 & 157 & 29 & 3 & +13.98 [8.60, 19.89] \\

MemoryBank & 500k & 817 & 879 & 95 & 33 & +6.19 [+4.00, +8.39] \\

\bottomrule

\end{tabular}

\end{table*}

For MemoryBank-500k, the paired prediction vectors give 95 rescues and 33 harms. The exact two-sided McNemar test is $p=3.8109453870922303\times 10^{-8}$; the paired bootstrap interval (10,000 replicates, seed \texttt{20260918}) is $[+3.996,+8.392]$ percentage points.




\subsection{Additional Results and Controls for RQ2}
\label{app:rq2}

\subsubsection{Complete Access and Representation Results}
\label{app:rq2-complete}

Table~\ref{tab:rq2-complete} reports exact correct-answer counts for the six
conditions in the main READ-stage comparison. All conditions retain the
same reference Host context and paired question populations. Extra Retrieval
continues the Host's BM25 ranking. Selected Raw exposes AffectLedger's entire
selected evidence sequence without reconstruction. Budget Raw packs complete
selected observations in frozen order under a nominal added-context ceiling
of 799 tokens (100k) or 926 tokens (500k), without splitting an observation;
it may therefore expose a smaller evidence subset than Selected Raw. Generic v2
and Full reconstruct the same selected evidence, differing in their
representation instructions. Generic v2 is the clarified-final version,
not the earlier Fact-style control.

\begin{table}[t]
\centering
\small
\caption{Complete CloneMem access and representation results (correct/N).}
\label{tab:rq2-complete}
\begin{tabular}{@{}lcc@{}}
\toprule
Condition & 100k ($N=186$) & 500k ($N=1001$) \\
\midrule
Host only (Base) & 160/186 & 845/1001 \\
Host + Extra Retrieval & 163/186 & 869/1001 \\
Host + Selected Raw & 165/186 & 901/1001 \\
Host + Budget Raw & 161/186 & 862/1001 \\
Host + Generic v2 & 169/186 & 879/1001 \\
Host + Relation-aware (Full) & 171/186 & 876/1001 \\
\bottomrule
\end{tabular}
\end{table}

Generic v2 is evaluated on all 186/1001 aligned questions with the
clarified-final prompt; the 30 clarified pilot reconstructions are incorporated
into the final frozen lineage, while old-prompt rows are excluded. Selected
evidence identity and order match canonical Full for all 1,187 questions.
The 100k Generic outputs comprise 176 schema-valid outputs, 173 nonempty
supplements and 13 empty supplements. At 500k, the corresponding counts are
990, 949, and 52. Empty or rejected supplements reuse Base; these are
not transport failures. The verified final lineage reports no transport
failures. Budget Raw yields a nonempty supplement in all questions; aggregate
artifacts do not establish a zero retry count.

\subsubsection{Historical Access Policy}
\label{app:historical-access}

AffectLedger retrieves eight semantic seeds from the cutoff-visible Ledger.
Same-reference expansion uses resolved reference identities, while temporal
expansion retrieves neighboring observations from the visible history. Both
channels operate on historical observations not already included among the
seeds. Candidates are combined and deduplicated. Selection preserves all
seeds, attempts coverage from both expansion channels when available, and
fills the remaining budget by query--evidence relevance. Duplicate source/span
pairs and per-reference overrepresentation are constrained. The final selected
sequence contains at most 16 observations.

Selected Raw, Generic v2, and Full are evaluated over the same selected
evidence. Budget Raw is formed by packing complete records from that sequence
under its token ceiling. Consequently, Budget Raw versus Full compares
accuracy under similar downstream context sizes, but it does not isolate
wording while holding the exposed evidence set fixed. Generic v2 versus Full
holds the selected evidence fixed and compares representation policies.

\subsubsection{Temporal Expansion and Reconstruction Factorial: Execution Audit}
\label{app:rq2-factorial}

The historical factorial crossed temporal expansion (on/off) with legacy
Fact-style or relation-aware reconstruction. It was not the clarified Generic
v2 comparison in the main experiment. Table~\ref{tab:rq2-factorial} retains
the frozen 100k cells and distinguishes original from repaired 500k results.
The latter are a repaired overlay on the archived execution, not a newly run
complete experiment. Disabling temporal expansion sets its candidate budget
to zero; the other configured pipeline stages remain unchanged.

\begin{table}[t]
\centering
\small
\caption{Historical factorial (correct/N). Original 500k results are execution-confounded; the repaired overlay retains one unresolved Base fallback.}
\label{tab:rq2-factorial}
\begin{tabular}{@{}llrcc@{}}
\toprule
Scale & Lineage & Temporal & Fact-style & Relation-aware \\
\midrule
\multirow{2}{*}{100k} & Frozen & On & 165/186 & 171/186 \\
 & Frozen & Off & 166/186 & 167/186 \\
\midrule
\multirow{2}{*}{500k} & Original & On & 813/1001 & 876/1001 \\
 & Original & Off & 885/1001 & 820/1001 \\
\midrule
\multirow{2}{*}{500k} & Repaired overlay & On & 884/1001 & 876/1001 \\
 & Repaired overlay & Off & 885/1001 & 893/1001 \\
\bottomrule
\end{tabular}
\end{table}

The per-question interaction is
$(R_{\mathrm{on}}-F_{\mathrm{on}})-(R_{\mathrm{off}}-F_{\mathrm{off}})$,
where $R$ and $F$ denote relation-aware and legacy Fact-style outcomes.
The 100k estimate is +2.69 percentage points (paired 95\% CI
$[-3.23,+8.60]$). The original 500k point estimate of +12.79 points
is not a valid positive-interaction finding: the original On--Fact-style
cell contained 506 affected execution records, while the Off--Relation-aware
cell contained 552 parse failures, mostly empty or whitespace provider
responses. Their saved answers do not establish that the intended
representation was actually supplied.

The repaired 500k overlay yields an interaction of $-1.60$ points
(paired 95\% CI $[-4.30,+1.10]$; 10,000 paired resamples, seed
\texttt{20260918}). Each cell retains $N=1001$ aligned scored outcomes,
but one eligible Off--Relation-aware request remained unresolved after
six attempts and uses a frozen Base fallback. Thus the repaired overlay
resolves the bulk of the execution failures without constituting an
unqualified all-repairs-complete factorial, and its CI crosses zero.
No stable positive interaction is inferred from this audit.

\subsubsection{Query-Agnostic Reconstruction}
\label{app:rq2-query-agnostic}

This control removes the current question from the reconstruction input while
retaining question-conditioned evidence selection, reconstruction model,
output contract, validation, and downstream answer procedure. Thus
query-agnostic refers only to direct reconstruction conditioning; the
evidence-access step remains question-conditioned. It tests the additional
contribution of direct question conditioning after historical access.

\begin{table}[t]
\centering
\caption{Direct query-conditioning control. Values are accuracy (\%).}
\label{tab:rq2-query-agnostic}
\begin{tabular}{@{}lcc@{}}
\toprule
Reconstruction & 100k & 500k \\
\midrule
Query-agnostic & 90.32 & 88.11 \\
Full AffectLedger & 91.94 & 87.51 \\
\bottomrule
\end{tabular}
\end{table}

The opposite numerical directions across scales do not establish a stable
benefit from direct question conditioning at reconstruction, given the
question-conditioned evidence selection already shared by both conditions.

\subsubsection{Persistent Write-Time Consolidation and Evidence Revisitation}
\label{app:fixed-consolidation}

The Fixed baseline incrementally maintains a single persistent, query-agnostic
longitudinal account using the same grounded local observations produced by
canonical AffectLedger WRITE. Updates are organized by source unit, and the
account available at a question cutoff is constructed only from observations
visible by that cutoff. Fixed does not revisit earlier local observations at
access time. Fixed+Raw supplies the persistent account and the same
AffectLedger-selected raw evidence exposed by the Selected Raw condition.
AffectLedger instead retains the local observations and constructs its
longitudinal account from selected evidence at access time. All conditions
retain the reference Host context and share the grounded observation substrate.

\begin{table}[t]
\centering
\small
\caption{Memory-lifecycle comparison. Accuracy is exact-choice percentage;
added tokens are the mean supplementary downstream context.}
\label{tab:fixed-consolidation}
\begin{tabular}{@{}llrrr@{}}
\toprule
Scale & Metric & Fixed & Fixed+Raw & Full \\
\midrule
\multirow{2}{*}{100k} & Accuracy (\%) & 79.57 & 91.94 & 91.94 \\
 & Added tokens & 8,766 & 10,317 & 799 \\
\midrule
\multirow{2}{*}{500k} & Accuracy (\%) & 85.51 & 89.21 & 87.51 \\
 & Added tokens & 9,179 & 10,764 & 926 \\
\bottomrule
\end{tabular}
\end{table}

At 100k, Fixed+Raw and Full each answer 171/186 questions correctly;
the Fixed+Raw--Full paired comparison contains 11 Fixed+Raw-only and
11 Full-only correct answers (Fixed+Raw minus Full: 0.00 points,
95\% CI $[-4.84,+4.84]$). At 500k, Fixed+Raw answers 893/1001
and Full 876/1001 correctly (67 Fixed+Raw-only and 50 Full-only;
Fixed+Raw minus Full: +1.70 points, 95\% CI $[-0.40,+3.90]$).
For Fixed alone versus Full, Full minus Fixed is +12.37 points at
100k (95\% CI $[+6.45,+18.28]$) and +2.00 points at 500k
(95\% CI $[-0.30,+4.30]$); the latter interval is expressed in the
same direction as the point estimate.

These are comparisons of the evaluated lifecycle designs, not a timing-only
ablation. Persistence, historical re-access, and reconstruction timing change
together. Fixed+Raw is rendered in the final-answer supplement order
\emph{Fixed account, then selected raw evidence}, after the native Host
context. The Fixed block includes cited supporting-evidence renderings;
selected evidence is therefore represented again in the appended Raw block.
This duplicate rendering contributes to the observed context size. No
condition truncates its terminal answer context in the archived comparison.
The design comparison does not isolate the contribution of repetition,
nor does it measure end-to-end compute, provider billing, or latency.

\subsubsection{Paired Mechanism Statistics}
\label{app:rq2-statistics}

Table~\ref{tab:rq2-statistics} presents the paired comparisons for the
main READ-stage controls and other clean comparisons. Each delta is Full
minus comparator in percentage points. Historical legacy Fact-style
factorial results are documented separately above; they are not presented
as the clarified Generic v2 control. Confidence intervals use 10,000
paired-question bootstrap replicates (seed \texttt{20260918}).

\begin{table*}[t]
\centering
\small
\caption{Paired comparisons with Full AffectLedger; deltas are percentage points.}
\label{tab:rq2-statistics}
\begin{tabular}{@{}llrl@{}}
\toprule
Scale & Comparator & $\Delta$ & 95\% CI \\
\midrule
100k & Base & +5.91 & [1.61, 10.75] \\
100k & Extra Retrieval & +4.30 & [0.00, 9.14] \\
100k & Selected Raw & +3.23 & [-1.61, 8.06] \\
100k & Budget Raw & +5.38 & [+0.54, +10.75] \\
100k & Generic v2 & +1.08 & [-2.69, +4.84] \\
100k & Query-agnostic & +1.61 & [-2.69, +5.91] \\
100k & Fixed & +12.37 & [+6.45, +18.28] \\
\midrule
500k & Base & +3.10 & [1.00, 5.09] \\
500k & Extra Retrieval & +0.70 & [-1.50, 2.90] \\
500k & Selected Raw & -2.50 & [-4.50, -0.50] \\
500k & Budget Raw & +1.40 & [-0.60, +3.50] \\
500k & Generic v2 & -0.30 & [-2.40, +1.80] \\
500k & Query-agnostic & -0.60 & [-2.80, +1.50] \\
500k & Fixed & +2.00 & [-0.30, +4.30] \\
\bottomrule
\end{tabular}
\end{table*}

\subsubsection{Answer-Level Correctness Transitions}
\label{app:rq2-transitions}

Table~\ref{tab:rq2-transitions} reports complete, aligned exact-choice
outcomes, not a qualitative sample. In the Base--Selected Raw comparison,
\emph{target-only} means Selected Raw-only; in all other rows, target-only
means Full-only. The categories are mutually exclusive and sum to $N$.

\begin{table*}[t]
\centering
\small
\caption{Complete RQ2 correctness transitions. Columns give both correct,
comparator-only, target-only, and neither correct.}
\label{tab:rq2-transitions}
\begin{tabular}{@{}llrrrrr@{}}
\toprule
Scale & Comparator $\rightarrow$ target & Both & Comp. only & Target only & Neither & $N$ \\
\midrule
100k & Base $\rightarrow$ Selected Raw & 154 & 6 & 11 & 15 & 186 \\
100k & Selected Raw $\rightarrow$ Full & 158 & 7 & 13 & 8 & 186 \\
100k & Budget Raw $\rightarrow$ Full & 154 & 7 & 17 & 8 & 186 \\
100k & Generic v2 $\rightarrow$ Full & 163 & 6 & 8 & 9 & 186 \\
\midrule
500k & Base $\rightarrow$ Selected Raw & 814 & 31 & 87 & 69 & 1001 \\
500k & Selected Raw $\rightarrow$ Full & 837 & 64 & 39 & 61 & 1001 \\
500k & Budget Raw $\rightarrow$ Full & 812 & 50 & 64 & 75 & 1001 \\
500k & Generic v2 $\rightarrow$ Full & 821 & 58 & 55 & 67 & 1001 \\
\bottomrule
\end{tabular}
\end{table*}

The transitions distinguish gains from selected evidence before reconstruction
from subsequent representation effects. They do not independently establish
why an individual answer changed; the trace-level inspection below provides
descriptive, rather than causal, interpretation.

\subsubsection{Context Cost}
\label{app:context-cost}

We count the actual rendered supplement appended to the unchanged Host's
final-answer context with \texttt{tiktoken o200k\_base}, excluding the native
Host context, answer output, WRITE computation, and reconstruction-provider
input/output. Table~\ref{tab:context-cost} reports complete-population mean
added tokens. Actual realized tokens need not equal nominal ceilings because
complete raw records are packed without splitting. In Fixed+Raw, the actual
combined rendered string is counted, including both blocks and their
separators; it is not reconstructed by adding rounded marginal means.

\begin{table}[t]
\centering
\small
\caption{Mean added downstream-context tokens (complete paired populations).}
\label{tab:context-cost}
\begin{tabular}{@{}lrr@{}}
\toprule
Supplement & 100k & 500k \\
\midrule
Base & 0 & 0 \\
Extra Retrieval & 1,022.10 & 1,164.28 \\
Selected Raw & 1,549.13 & 1,584.00 \\
Budget Raw & 763.82 & 888.61 \\
Generic v2 & 1,022.25 & 1,010.76 \\
Relation-aware (Full) & 798.80 & 925.74 \\
Fixed account & 8,766.48 & 9,179.44 \\
Fixed+Raw combined & 10,316.57 & 10,764.43 \\
\bottomrule
\end{tabular}
\end{table}

Selected Raw has median added tokens 1,554.5 (100k) and 1,582.0
(500k); Full has median 831.5 and 951.0. Compared with complete
Selected Raw, Full reduces mean added context by 48.4\% and 41.6\%
respectively. Compared with the evaluated Fixed+Raw combined supplement,
it reduces added context by 92.3\% and 91.4\%, respectively. These are
answer-time context measurements; they are not end-to-end latency, API
usage, dollar costs, or a general estimate for all persistent-memory designs.

\subsubsection{Qualitative Trace Audit}
\label{app:rq2-trace-audit}

The first-pass, trace-grounded inspection contains 16 sampled transition
headings corresponding to 15 distinct questions; one question occurs in
two transition strata. Sampling uses aligned Host rendering, selected
observations, reconstruction claims/citations, and downstream answers.
The audit describes evidence recovered beyond Host context, explicit
cross-time organization, omission or compression of selected details,
changed emphasis, and unavailable or empty outputs. Its frequencies are
descriptive of this inspection, not estimates over the complete CloneMem
populations.

Provenance/identifier validation, claim-level semantic support, and
answer-level correctness are separate notions. A validator PASS verifies
that accepted claims satisfy the output and evidence-identifier contract;
it does not independently verify that every proposition is semantically
faithful. A supported reconstructed account can nevertheless omit or
downweight a detail decisive for a downstream question, and the final
answer can be incorrect despite a valid nonempty supplement. In the
sample, Generic v2 failures include citations outside selected evidence
and negative/uncertainty meta-claims; other errors involve empty output
or incorrect answering after a valid nonempty supplement. Figure~\ref{fig:cases}
illustrates three representative transformations without implying that
these cases quantify the population-wide frequency of any mechanism.

\textbf{Discordant-case inspection.} We examined all 64 CloneMem-500k questions answered correctly by Selected Raw but incorrectly by Full, using aligned selected evidence, reconstruction claims, and final answers. Recurring patterns include the loss of question-discriminating details, shifts in emphasis, and incomplete longitudinal trajectories. Other disagreements involve evidence-selection gaps or downstream answer errors. In one representative case, a distinction between success and career advancement is generalized into broader life priorities, removing information relevant to the answer.

\textbf{Multi-event longitudinal reconstruction.} A CloneMem-500k trace illustrates the integration of several historical factors across approximately 18 months. Selected observations describe initial hesitation, competing commitments to a partner, parents, and career, subsequent priority realignment, and later future-oriented commitment. These observations originate from distinct source records.

\begin{table}[t]
\centering
\small
\caption{Selected observations from distinct source records in the multi-event longitudinal trace.}
\label{tab:multi-event-trace}
\begin{tabular}{@{}p{1.6cm}p{10.8cm}@{}}
\toprule
Date & Selected evidence excerpt \\
\midrule
2022-08-22 & "I was hesitating back then." \\
2023-07-05 & "If I choose Chen Hao, I’ll feel so guilty toward my parents." \\
2023-07-25 & "Am I being too greedy, wanting career growth, time for family, and a good relationship with Chen Hao all at once?" \\
2023-07-25 & "Now that priorities have been realigned, I feel much clearer." \\
2024-02-11 & "Work is important, but being there for you and planning the future with Chen Hao is just as important to me." \\
\bottomrule
\end{tabular}
\end{table}

The reconstructed claims connect early hesitation, competing commitments, priority realignment, and later certainty. One claim explicitly relates growing certainty to competing commitments involving Chen Hao, work, and family, citing observations from July 2023. Full answers this question correctly, whereas Selected Raw does not.

\subsubsection{Claim-level Semantic Faithfulness Audit}

We conducted a human semantic-faithfulness audit on 80 sampled CloneMem questions, with 40 questions at each history scale. A total of 154 citation-addressable claims from 67 questions were evaluated for semantic support against their cited observations.

\begin{table}[t]
\centering
\small
\caption{Claim-level semantic-faithfulness audit outcomes by history scale.}
\label{tab:semantic-faithfulness}
\begin{tabular}{@{}lrrrr@{}}
\toprule
Scale & Supported & Unsupported & Ambiguous & Total \\
\midrule
100k & 61 & 7 & 3 & 71 \\
500k & 73 & 10 & 0 & 83 \\
Total & 134 & 17 & 3 & 154 \\
\bottomrule
\end{tabular}
\end{table}

Overall, 134 claims (87.0\%) were Supported, 17 (11.0\%) Unsupported, and 3 (1.9\%) Ambiguous. Unsupported claims involved temporal or event-sequence distortions (6), factual details or actor attribution (6), causal or motivational relationships (4), and longitudinal change (1).

Ten entries with missing or invalid citations were tracked separately. Thirteen sampled questions contained no citation-addressable claims. The support rate is calculated over the 154 evaluable claims.

\subsubsection{Length-Capped Generic Reconstruction}

We first tested length matching through reconstruction instructions. In a 30-question pilot at each scale, only 4/30 Generic outputs at 100k and 8/30 at 500k fell within $\pm$20\% of their paired Full token targets.

We subsequently evaluated Length-Capped Generic Reconstruction on all 186 CloneMem-100k and 1,001 CloneMem-500k questions. Frozen Generic supplements were deterministically truncated to the corresponding Full supplement token budgets using the \texttt{o200k\_base} tokenizer; shorter supplements remained unchanged. The original Host context and evaluation settings were preserved.

\begin{table}[t]
\centering
\small
\caption{CloneMem accuracy under Generic, length-capped Generic, and relation-aware Full reconstruction.}
\label{tab:length-capped-generic}
\begin{tabular}{@{}lrr@{}}
\toprule
Condition & 100k accuracy & 500k accuracy \\
\midrule
Generic Reconstruction & 90.86\% & 87.81\% \\
Length-Capped Generic Reconstruction & 83.87\% & 80.62\% \\
Relation-aware Full & 91.94\% & 87.51\% \\
\bottomrule
\end{tabular}
\end{table}

Under the paired token budgets, Full exceeds Length-Capped Generic Reconstruction by 8.06 percentage points at 100k and 6.89 points at 500k. The comparison characterizes the effects of reducing the downstream context length of frozen Generic outputs.

\subsection{Complete Results for RQ3}

\label{app:rq3}

\subsubsection{Benchmark-Level Results}

Table~\ref{tab:rq3-full} reports the complete benchmark-level comparisons, retaining the native metric for each evaluation.

\begin{table*}[t]

\centering

\caption{Complete aggregate results for additional RQ3 benchmarks. Metrics are reported on their native scales.}

\label{tab:rq3-full}

\begin{tabular}{llrccc}

\toprule

Benchmark & Metric & $N$ & Base & +AffectLedger & $\Delta$ \\

\midrule

BEAM-128K & Native rubric & 400 & 0.3579 & 0.3890 & +0.0312 \\

PersonaMem-128K & Accuracy & 2727 & 0.6175 & 0.6036 & -0.0139 \\

REALTALK & Semantic judge & 728 & 0.6470 & 0.6690 & +0.0220 \\

REALTALK & Lexical & 728 & 0.2908 & 0.2894 & -0.0014 \\

ES-MemEval & Official F1 & 1427 & 0.3219 & 0.3182 & -0.0037 \\

ES-MemEval & Mean judge & 1427 & 1.3966 & 1.3973 & +0.0007 \\

LoCoMo & Official aggregate & 1986 & 0.5058 & 0.4580 & -0.0478 \\

\bottomrule

\end{tabular}

\end{table*}

\subsubsection{CloneMem Capability Breakdown}

\label{app:clonemem-categories}

Table~\ref{tab:clonemem-categories} reports all native CloneMem task categories at both history scales.

\begin{table*}[t]

\centering

\small

\caption{Complete native task-category accuracy on CloneMem. $\Delta$ denotes percentage-point change.}

\label{tab:clonemem-categories}

\begin{tabular}{lrrrr|rrrr}

\toprule

& \multicolumn{4}{c|}{CloneMem-100k}

& \multicolumn{4}{c}{CloneMem-500k} \\

\cmidrule(lr){2-5}

\cmidrule(lr){6-9}

Category & $N$ & Base & +AL & $\Delta$

& $N$ & Base & +AL & $\Delta$ \\

\midrule

Causal

& 28 & 71.43 & 92.86 & +21.43

& 174 & 79.31 & 85.63 & +6.32 \\

Comparison

& 19 & 94.74 & 89.47 & -5.26

& 160 & 89.38 & 93.75 & +4.37 \\

Counterfactual

& 37 & 86.49 & 86.49 & 0.00

& 151 & 72.19 & 80.13 & +7.95 \\

Inference

& 23 & 95.65 & 95.65 & 0.00

& 102 & 92.16 & 90.20 & -1.96 \\

Pattern

& 33 & 96.97 & 96.97 & 0.00

& 161 & 81.37 & 81.99 & +0.62 \\

Trajectory

& 33 & 72.73 & 90.91 & +18.18

& 157 & 86.62 & 91.08 & +4.46 \\

Unanswerable

& 13 & 92.31 & 92.31 & 0.00

& 96 & 97.92 & 92.71 & -5.21 \\

\bottomrule

\end{tabular}

\end{table*}

\subsubsection{BEAM Category Results}

\label{app:beam-categories}

Each BEAM native category contains 40 examples.

\begin{table*}[t]

\centering

\caption{Complete category-level results on BEAM-128K. Values are the native rubric scores expressed on a 0--100 scale; $\Delta$ is the absolute point change.}

\label{tab:beam-categories}

\begin{tabular}{lrrr}

\toprule

Category & Base & +AffectLedger & $\Delta$ \\

\midrule

Abstention & 42.50 & 37.50 & -5.00 \\

Contradiction resolution & 5.31 & 6.88 & +1.56 \\

Event ordering & 17.84 & 17.43 & -0.41 \\

Information extraction & 59.74 & 58.70 & -1.04 \\

Instruction following & 46.25 & 47.50 & +1.25 \\

Knowledge update & 26.25 & 41.25 & +15.00 \\

Multi-session reasoning & 37.85 & 41.21 & +3.36 \\

Preference following & 59.79 & 69.38 & +9.58 \\

Summarization & 26.07 & 32.95 & +6.89 \\

Temporal reasoning & 36.25 & 36.25 & 0.00 \\

\bottomrule

\end{tabular}

\end{table*}

\subsubsection{PersonaMem Category Results}

\label{app:personamem-categories}

\begin{table*}[t]

\centering

\caption{Complete native question-type accuracy on PersonaMem-128K. Values are percentages; $\Delta$ denotes percentage-point change.}

\label{tab:personamem-categories}

\begin{tabular}{lrrrr}

\toprule

Question type & $N$ & Base & +AffectLedger & $\Delta$ \\

\midrule

Acknowledge latest user preferences & 866 & 67.90 & 66.28 & -1.62 \\

Generalize to new scenarios & 213 & 47.89 & 50.23 & +2.35 \\

Preference-aligned recommendations & 349 & 53.58 & 49.57 & -4.01 \\

Recall user-shared facts & 171 & 76.02 & 74.85 & -1.17 \\

Revisit reasons behind preference updates & 269 & 86.62 & 86.25 & -0.37 \\

Suggest new ideas & 518 & 35.52 & 32.24 & -3.28 \\

Track full preference evolution & 341 & 76.25 & 77.71 & +1.47 \\

\bottomrule

\end{tabular}

\end{table*}

\subsubsection{REALTALK Category Results}

\label{app:realtalk-categories}

REALTALK uses the full available conversation history as its reference context. Table~\ref{tab:realtalk-categories} reports the separate semantic-judge scores used for the capability analysis.

\begin{table}[t]

\centering

\caption{REALTALK semantic-judge results by native category, expressed on a 0--100 scale.}

\label{tab:realtalk-categories}

\begin{tabular}{lrrrr}

\toprule

Category & $N$ & Base & +AL & $\Delta$ \\

\midrule

Temporal reasoning & 319 & 67.40 & 70.22 & +2.82 \\

Commonsense & 108 & 54.63 & 57.41 & +2.78 \\

Multi-hop & 301 & 65.45 & 66.78 & +1.33 \\

\bottomrule

\end{tabular}

\end{table}

The semantic and lexical evaluations are distinct. The aggregate lexical score changes from 0.2908 to 0.2894; it is not interchangeable with the semantic-judge result.

\subsubsection{Statistical Summary}

\label{app:rq3-statistics}

Table~\ref{tab:rq3-statistics} summarizes the paired uncertainty estimates for the additional benchmark-level evaluations.

\begin{table*}[t]

\centering

\small

\caption{Paired benchmark-level differences and bootstrap confidence intervals. Differences are +AffectLedger minus Base, expressed in the native metric.}

\label{tab:rq3-statistics}

\begin{tabular}{lll}

\toprule

Benchmark / metric & Difference & 95\% CI \\

\midrule

BEAM native rubric & +0.0312 & [+0.0026, +0.0589] \\

PersonaMem accuracy & -0.0139 & [-0.0297, +0.0015] \\

REALTALK semantic & +0.0220 & [-0.0082, +0.0522] \\

REALTALK lexical & -0.0014 & [-0.0145, +0.0112] \\

ES-MemEval F1 & -0.0037 & [-0.0099, +0.0022] \\

ES-MemEval mean judge & +0.0007 & [-0.0252, +0.0273] \\

LoCoMo aggregate & -0.0478 & [-0.0610, -0.0352] \\

\bottomrule

\end{tabular}

\end{table*}




\subsection{Qualitative Case Details}

\label{app:qualitative-cases}

Figure~\ref{fig:cases} illustrates three distinct READ-stage properties: recovery of relevant historical evidence, organization of a fixed evidence set, and compact representation of selected history.

\subsubsection{Selective-Access Rescue}

\label{app:case-access}

The first example is drawn from CloneMem-500k (\texttt{0cd30bad-}\allowbreak\texttt{ebc1-}\allowbreak\texttt{47af-}\allowbreak\texttt{974d-}\allowbreak\texttt{cc5c04bf373a}), category counterfactual/opinion. The question asks whether the later three-year plan would have existed without the earlier realization that the problem was the self rather than the profession. The top-8 Host context contains the later operations commitment and three-year plan, but not the complete earlier career-choice-to-self transition. AffectLedger selects the following exact spans: \emph{“Will I regret changing careers”} (2022-06-10), \emph{“I’m starting to think that maybe the problem isn't actually my career choice.”} (2022-07-02), \emph{“I’ve realized the problem isn't the career; it’s me.”} (2022-07-11), and a later concern about persistence, support, and plan feasibility (2023-04-05). The Base answer is E and the augmented answer is B (the gold choice). This separates the Host context from the selected Ledger evidence and does not assert a source quote beyond the archived spans.

\subsubsection{Relation-Aware Reconstruction Rescue}

\label{app:case-reconstruction}

The second example comes from CloneMem-100k (\texttt{e539c6c9-}\allowbreak\texttt{c703-}\allowbreak\texttt{44e4-}\allowbreak\texttt{8e62-}\allowbreak\texttt{dd0d7b754617}). The question concerns a longer-term transition from exhaustion and breakdown to a more recent change in self-understanding and intention.

All three conditions use the same selected evidence. The Fact-style condition is the legacy factorial comparator, rather than Generic v2 in Table 2. Their downstream outcomes are shown in Table 22. Their downstream outcomes are shown in Table~\ref{tab:case-reconstruction}.

\begin{table}[t]

\centering

\caption{Representation comparison for the reconstruction-rescue case.}

\label{tab:case-reconstruction}

\begin{tabular}{lc}

\toprule

Representation & Answer \\

\midrule

Selected Raw & Incorrect \\

Legacy Fact-style & Incorrect \\

Relation-aware & Correct \\

\bottomrule

\end{tabular}

\end{table}

The relation-aware representation makes the phase structure explicit: earlier exhaustion and breakdown are followed by later understanding and intention. The example illustrates a representation effect over a fixed evidence set, rather than a difference in retrieval.

\subsubsection{Compact Reconstruction}

\label{app:case-compact}

The third example is drawn from CloneMem-500k (\texttt{58f74ad8-}\allowbreak\texttt{cc77-}\allowbreak\texttt{4ebd-}\allowbreak\texttt{97dd-}\allowbreak\texttt{46c298aab146}). The question concerns how experiences of being understood changed the user's interpretation of communication and understanding within their family.

The selected evidence contains 16 observations across eight timestamps. Selected Raw supplies 1,553 added tokens, while relation-aware reconstruction produces a single claim supported by five observations across five timestamps, requiring 769 added tokens. The reconstruction validator is PASS, but its recorded semantic support status is \texttt{partial}; this is a contract-valid trace, not independent semantic-faithfulness verification.

\begin{table}[t]

\centering

\caption{Context reduction in the compact-reconstruction case.}

\label{tab:case-compact}

\begin{tabular}{lcc}

\toprule

Representation & Added tokens & Answer \\

\midrule

Selected Raw & 1553 & Correct \\

Relation-aware & 769 & Correct \\

\bottomrule

\end{tabular}

\end{table}

The reconstruction reduces added context by 784 tokens (50.5\%) while preserving the correct downstream answer. The reconstructed account links the experience of feeling understood to a later reconsideration of what understanding and communication could mean.




\subsection{Computational Footprint and Reproducibility}

\label{app:reproducibility}

\subsubsection{Computational Footprint}
\label{app:computational-footprint}

We distinguish one-time Ledger construction, access-time reconstruction,
and answer-time supplementary context. Table~\ref{tab:computational-footprint}
reports observed SQLite storage and terminal WRITE outcomes. The
\emph{nonfailed outcomes} column includes units that produced no eligible
affective observation or were skipped by provenance checks; it should not
be interpreted as a count of successful model responses.

\begin{table}[t]
\centering
\small
\caption{Persisted Ledger construction footprint. SQLite bytes exclude
separately rebuildable indexes and caches.}
\label{tab:computational-footprint}
\resizebox{\columnwidth}{!}{%
\begin{tabular}{@{}lrrrrr@{}}
\toprule
Population & Source units & Nonfailed & Accepted units & Ledger entries & SQLite bytes \\
\midrule
CloneMem-100k & 1,048 & 1,046 & 848 & 4,177 & 3,899,392 \\
CloneMem-500k & 7,441 & 7,436 & 5,682 & 27,693 & 25,522,176 \\
ES-MemEval & 4,689 & 4,673 & 3,241 & 4,198 & 3,497,984 \\
\bottomrule
\end{tabular}%
}
\end{table}

For canonical CloneMem WRITE, the persisted semantic-attempt records contain
1,609 attempts and 1,204 successful model responses over 1,048 source units
at 100k, and 13,368 attempts and 12,591 successful model responses over
7,441 units at 500k. These attempt- and source-unit denominators are
different. Additional deterministic processing and index operations are
not converted into model-call estimates.

\begin{table}[t]
\centering
\small
\caption{Canonical READ reconstruction attempts and final supplements.
Counts distinguish unique questions from persisted attempts.}
\label{tab:read-footprint}
\begin{tabular}{@{}lrrrr@{}}
\toprule
Scale & Questions & Attempts & Successes & Empty supplements \\
\midrule
100k & 186 & 378 & 186 & 33 \\
500k & 1,001 & 1,366 & 1,001 & 73 \\
\bottomrule
\end{tabular}
\end{table}

There is one successful terminal reconstruction per aligned question,
\emph{not} one attempt per question. The remaining 192 (100k) and 365
(500k) persisted attempts are additional/failed attempts. Their archived
fields do not reliably separate transport retries from semantic retries.
The final nonempty supplements number 153/186 and 928/1001, respectively.
Canonical provider input/output token usage, reliable end-to-end latency,
provider billing, and dollar cost are unavailable from the frozen fields.
Consequently, we report only the directly observed attempt counts,
SQLite footprint, and offline \texttt{o200k\_base} added answer-time
context statistics in Table~\ref{tab:context-cost}; no end-to-end
cost claim is made.

\subsubsection{Run Lineage and Result Verification}

\label{app:run-lineage}

The reported results correspond to frozen experiment configurations and identifiable terminal artifacts. The experiment records preserve benchmark splits, Host configurations, model roles, prompt versions, evaluation metrics, and per-question results where available.

The canonical CloneMem populations contain 186 and 1,001 questions at the two history scales. The access and representation comparisons reuse the same question populations and Host contexts; the factorial conditions preserve paired question alignment. Benchmark-specific native metrics are retained rather than converted into a common accuracy measure.

The supplementary evidence package includes anonymized aggregate results,
release-safe paired score vectors where frozen fields were available,
configuration and prompt snapshots, and a manifest connecting reportable
results to their evaluated artifacts. Source code and full conversation
corpora are not included. Unavailable fields are marked as such rather than
reconstructed.

Prompt blocks distinguish recovered evaluated static instructions from
request templates and unavailable wrappers. The clarified Generic v2
static version is identified separately from request-level hashes and from
the historical Fact-style control.

\end{document}